\documentclass[runningheads]{ipmi_llncs}
\usepackage[T1]{fontenc}
\usepackage{newtxtext}
\usepackage{amsmath,amssymb,bm}
\usepackage[varvw]{newtxmath}

\usepackage{graphicx}
\usepackage{float}
\usepackage{amsmath,amssymb,bm}
\usepackage{booktabs}
\usepackage{url}

\newcommand{\method}{QuAnchor}
\begin{document}
\title{Where Should the Samples Go? Anchor-Guided Joint Reconstruction for Fast Quantitative MRI}
\titlerunning{QuAnchor for Fast Quantitative MRI}
%
%

%

\author{
Md Hasibul Husain Hisham \and
Kaysen Hansen \and
Jason Kraig Mendes \and
Ganesh Adluru \and
Edward DiBella \and
Shireen Elhabian
}

\authorrunning{M. H. H. Hisham et al.}

\institute{University of Utah}
\maketitle              

\begin{abstract}
High-resolution (1mm isotropic) 3D saturation-recovery $T_1$ mapping could significantly improve imaging of the thin left atrium compared to current methods. This approach requires multiple image contrasts to fit to obtain T1 maps. For fully sampled images at such high resolution, each image contrast takes on the order of 15 minutes in our preclinical free-breathing protocol.
Accelerating such scans raises a basic question. Where should a fixed
number of k-space samples go? 
We give more samples to the anchor image without preparation weighting and fewer to the two prepared images.
We propose \method{}, a joint unrolled
network that uses the anchor to guide their reconstruction. It fuses
features at matching locations and adapts to the sampling allocation.
Soft data consistency keeps each estimate close to the measurements. 
We compare this design with uniform sampling at the same budget on 3D $T_1$ data from nine subjects and on public 2D $T_2$ data from 20 CMRxRecon test subjects.
Without guidance the anchor-dense split performs worse than uniform sampling.
Guidance helps the anchor-dense split more than the uniform split.
With guidance its pixelwise MAE is lower than uniform sampling (16.55 against 17.42 ms for $T_1$ and 6.46 against 6.68 ms for $T_2$).
This gap is borderline for $T_1$ and its interval includes zero for $T_2$.
These results suggest that extra anchor samples are useful mainly when they guide the other images.

\end{abstract}
    
\section{Introduction}
\label{sec:introduction}

Magnetic resonance imaging (MRI) reconstructs anatomical images from spatial-frequency (k-space) measurements. Varying the acquisition settings generates complementary tissue contrasts, whose time-dependent signals can be fitted voxelwise to estimate intrinsic relaxation times~\cite{wang2024cmrxrecon}. In particular, $T_1$ mapping uses inversion-recovery/ saturation-recovery delays~\cite{chow2014sasha}, whereas $T_2$ mapping tips magnetization into the transverse plane, gives T2-weighting and tips back to allow readout of a T2-weighted image~\cite{wang2024cmrxrecon}.
High-resolution, free-breathing 3D saturation-recovery $T_1$ mapping requires several volumetric contrasts, each with a substantial acquisition burden~\cite{guo2018freebreathing3d,si2024msava}.
Our in-house preclinical acquisition for left atrial mapping comprises a non-saturated volume and two volumes acquired with different saturation-recovery timings.
Fitting the signal across these contrasts at each voxel estimates $T_1$, the time constant for recovery of longitudinal magnetization.
The scanner records each volume in k-space, and the k-space measurements can be redistributed across the three acquisitions.
At a fixed total count, denser sampling of the non-saturated anchor leaves fewer measurements for the two prepared volumes.
The question is whether the better-sampled anchor can guide reconstruction of those volumes and preserve the contrast relationships needed for accurate $T_1$ maps.

\begin{figure}[]
  \centering
  \includegraphics[width=0.82\linewidth]{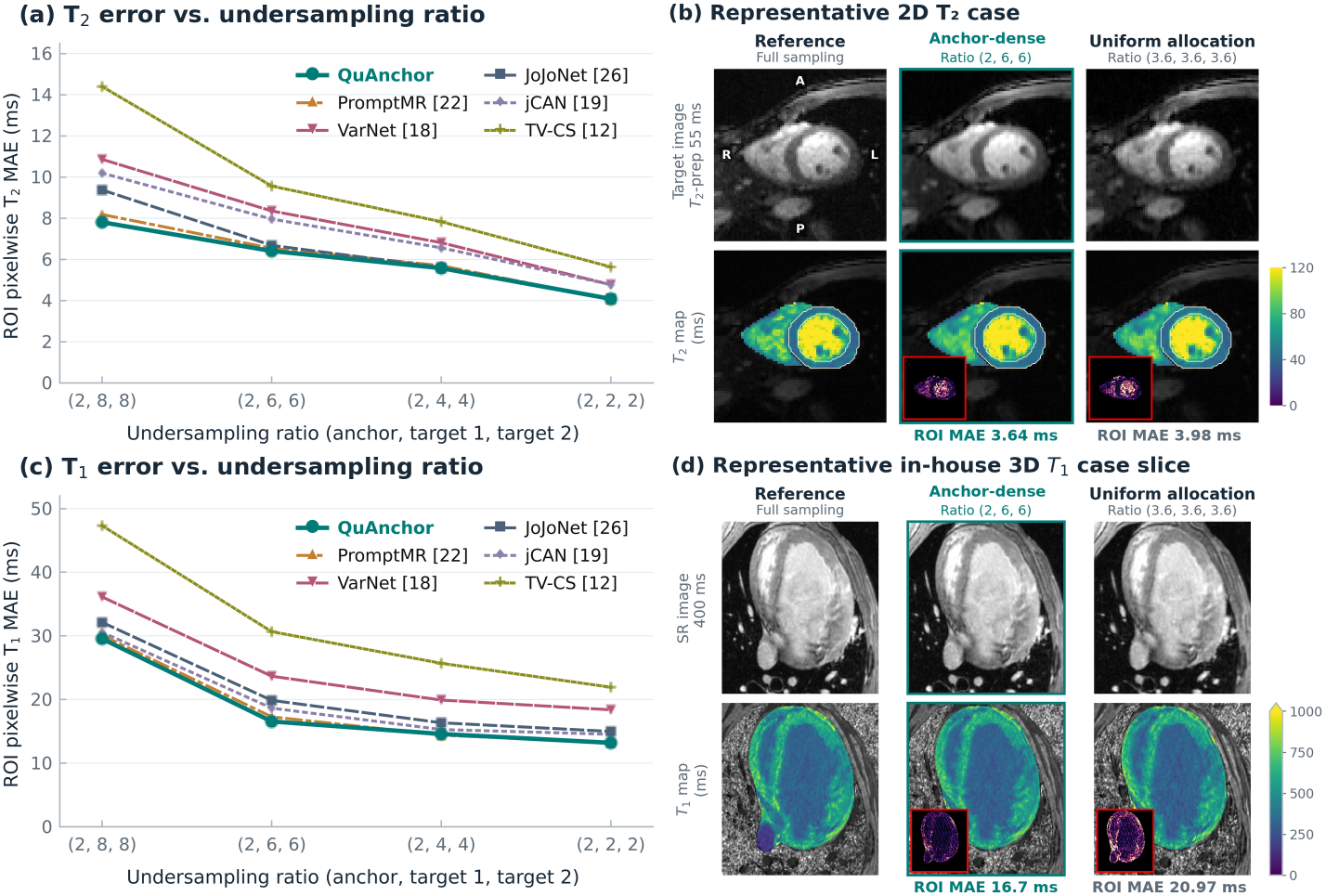}
  \caption{Effect of sampling allocation on map accuracy. (a) Average $T_2$ error on the 2D CMRxRecon test set at four sampling settings. (b) Example $T_2$ case at a matched budget. (c,\,d) The same for the in-house 3D $T_1$ data. Red boxes show absolute map error. Keyhole~\cite{vanvaals1993keyhole} is omitted from (a) and (c) because its error is much higher (see Fig.~\ref{fig:recon}).}
  \label{fig:budget}
\end{figure}

Accelerated MRI addresses the acquisition burden by recording only part of k-space and reconstructing the missing information.
Compressed sensing uses sparse image representations at sub-Nyquist rate to constrain this inverse problem~\cite{lustig2007sparse}, while learned methods obtain reconstruction priors from training data~\cite{sriram2020varnet}.
When several contrasts depict the same anatomy, joint networks can also share information across images~\cite{polak2020jvn,xin2024promptmr}.
Reference-guided methods make this sharing explicit by using an acquired image to guide a more sparsely sampled target~\cite{zhou2020dudornet,sun2024jcan}.
Learning the acquisition extends this principle further by optimizing sampling patterns and contrast-specific rates~\cite{zhao2022jojonet,liu2025srmnet}.
Together, these approaches establish that both reconstruction and sampling allocation matter.

Quantitative mapping depends on the relative signals across contrasts, so visually subtle reconstruction errors can distort the estimated relaxation curve~\cite{kellman2014optimized,byanju2022teusqa}.
Cardiac $T_1$ mapping supports tissue characterization, including assessment of the left atrial myocardium, and $T_2$ mapping is sensitive to myocardial edema~\cite{beinart2013atrial,giri2009t2quantification}.
A denser anchor can improve the signal that it contributes to the fit and can help the reconstruction recover shared anatomy in the targets.
The target measurements still need to resolve contrast-specific signal changes.

We propose \method{}, which uses the anchor as an image prior and adapts to the sampling allocation.
The network fuses anchor features into each target at matching locations and applies data-consistency updates to preserve fidelity to the measurements.
The preclinical 3D $T_1$ evaluation examines the strategy for volumetric saturation recovery.
We use the public 2D CMRxRecon $T_2$ series as a reproducible proof of concept for a different relaxation model~\cite{wang2024cmrxrecon}.
Its unprepared image at 0\,ms serves as the anchor for two contrasts that sample transverse decay.
We
assess the acquisition tradeoff through the aggregate comparison and representative
reconstructions in Figure ~\ref{fig:budget}.

The contributions of this paper are outlined as follows: 
\begin{itemize}
    \item We study how to split a fixed k-space budget between the anchor and the other images. We judge each split by the error of the final parameter map.
    \item We find guidance helps the anchor-dense split more than the uniform split. Without guidance it loses to uniform sampling, and with guidance it is slightly better (16.55 against 17.42 ms for $T_1$). The gap is borderline for $T_1$ and inconclusive for $T_2$.
    \item We introduce \method{}, a joint reconstruction that combines multi-scale image guidance with soft data consistency and allocation conditioning.
\end{itemize}

\section{Related Work}
\label{sec:related}

\subsubsection{Joint Reconstruction across Contrasts}
Classical compressed sensing exploits sparsity within an image~\cite{lustig2007sparse}, while joint formulations extend the prior across a contrast series.
Bilgic et al.\ couple image gradients through a hierarchical Bayesian model and identify asymmetric sampling as a promising extension~\cite{bilgic2011multicontrast}.
Polak et al.\ learn a joint variational reconstruction that combines shared features with complementary sampling patterns~\cite{polak2020jvn}.
For cardiac MRI, PromptMR incorporates neighboring frames or contrasts into an unrolled network~\cite{xin2024promptmr}.
These methods improve reconstruction at given sampling settings.
Our work examines the acquisition decision that precedes reconstruction: how to split a fixed k-space budget so that information sharing improves the derived parameter map.

\subsubsection{Reconstruction with an Image Prior/ Anchor}
An acquired image can provide a direct source of subject-specific information for reconstructing another contrast.
Keyhole imaging implements an early form of this idea by reusing spatial-frequency information from a reference acquisition~\cite{vanvaals1993keyhole}.
Learned approaches replace direct reuse with feature-based guidance.
DuDoRNet incorporates a $T_1$-weighted prior in image and k-space reconstruction~\cite{zhou2020dudornet}, while jCAN exchanges features through cross-attention~\cite{sun2024jcan}.
Global cross-attention lets every target location read from every prior location, which is a poor fit for a registered series in which the helpful prior structure lies at the same location.
The feature maps of an undersampled image also carry aliasing and noise, and a query can match and copy these artifacts from unrelated pixels.
The model may then fit such spurious correspondences instead of the shared anatomy, and the risk grows when training subjects are few.
We therefore fuse the prior at matching locations through convolutional features, and we test global cross-attention as an ablation.
The cost of obtaining the prior is also part of the comparison.
Dar et al.\ consider an undersampled source contrast in a fixed-time experiment, establishing that unequal acquisition is already a meaningful design choice~\cite{dar2020prior}.
We study this choice with the parameter map as the endpoint and reconstruct the prior within the joint model.
A further distinction concerns how the prior is used.
In vSENSE, a densely sampled frame improves the coil sensitivities used to reconstruct other frames~\cite{zhang2017vsense}.
This provides a competing explanation for gains from a dense prior, which we address by using the same coil calibration in all conditions.

\subsubsection{Learning the Acquisition for Quantitative Mapping}
Learning-based acquisition methods optimize which measurements are collected alongside the reconstruction itself.
JoJoNet learns sampling patterns and contrast-specific acceleration rates with a recurrent multi-contrast reconstruction~\cite{zhao2022jojonet}.
Its downstream-task objective makes it a direct precedent for unequal allocation.
For quantitative imaging, mcLARO jointly optimizes sampling and feature fusion across contrasts~\cite{zhang2024mclaro}.
SRM-Net couples sampling, reconstruction, and map estimation under an overall sparsity constraint~\cite{liu2025srmnet}.
T1-PILOT further incorporates a relaxation model when learning non-Cartesian sampling trajectories for cardiac $T_1$ mapping~\cite{shor2026t1pilot}. 
These studies establish the importance of optimizing acquisition for the final task.
We therefore compare dense-prior and uniform allocations on the same reconstruction backbone and isolate guidance through matched-budget controls.



\section{Method}
\label{sec:method}

\begin{figure*}[]
  \centering
  \includegraphics[width=0.89 \textwidth]{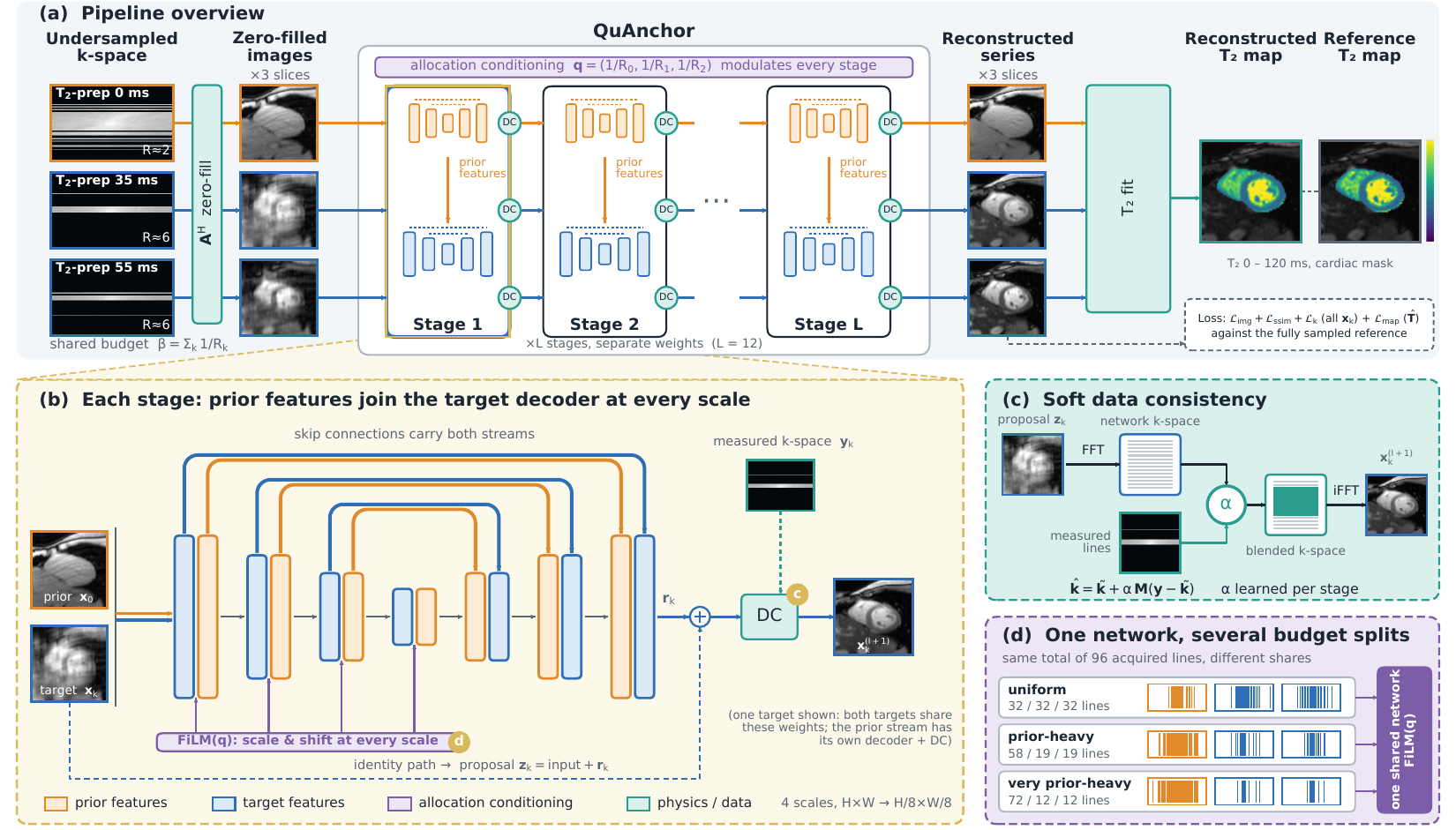}
  \caption{Overview of QuAnchor illustrated with a $T_2$ example. A fixed budget of k-space lines per slice is distributed across the anchor and two targets. A joint unrolled network reconstructs the three contrasts, which are then fitted to a $T_2$ map.}
  \label{fig:pipeline}
\end{figure*}

We treat the k-space lines of a whole quantitative series as one shared budget.
Figure~2 shows the full pipeline.

\subsection{Measurements and Sampling Budget}
\label{sec:method-budget}

A quantitative series contains $M$ images $\bm{x}_0,\ldots,\bm{x}_{M-1}$ of the same slice or volume.
Each image $\bm{x}_k\in\mathbb{C}^{P}$ is a vectorized array of $P$ pixels in 2D or voxels in 3D.
The index $k\in\{0,\ldots,M-1\}$ identifies its contrast.
We call $\bm{x}_0$ the \emph{anchor} and $\bm{x}_1,\ldots,\bm{x}_{M-1}$ the \emph{targets}.

The scanner records the signal with $C$ receiver coils.
Coil $c\in\{1,\ldots,C\}$ sees each image weighted by its sensitivity map $\bm{s}_c\in\mathbb{C}^{P}$.
Let $\Omega_k\subseteq\{1,\ldots,P\}$ be the set of $m_k=|\Omega_k|$ k-space locations acquired for image $k$.
The measurements $\bm{y}_{k,c}\in\mathbb{C}^{m_k}$ of image $k$ from coil $c$ are
\begin{equation}
 \bm{y}_{k,c}=\mathbf{P}_{\Omega_k}\,\mathbf{F}\,(\bm{s}_c\odot \bm{x}_k)+\bm{\epsilon}_{k,c}.
 \label{eq:forward}
\end{equation}
Here $\odot$ is elementwise multiplication and $\mathbf{F}\in\mathbb{C}^{P\times P}$ is the unitary Fourier transform in 2D or 3D.
The matrix $\mathbf{P}_{\Omega_k}\in\{0,1\}^{m_k\times P}$ keeps only the locations in $\Omega_k$, and $\bm{\epsilon}_{k,c}\in\mathbb{C}^{m_k}$ is measurement noise.
We stack all coils into one measurement vector $\bm{y}_k\in\mathbb{C}^{Cm_k}$ and one forward operator $\mathbf{A}_k\in\mathbb{C}^{Cm_k\times P}$, so that $\bm{y}_k\approx\mathbf{A}_k\bm{x}_k$.
Its conjugate transpose $\mathbf{A}_k^{H}\in\mathbb{C}^{P\times Cm_k}$ maps measurements back to image space.
All images share the same sensitivity maps, which assumes the coils and patient do not move within the series.
We combine coils with these sensitivity maps (ESPIRiT/Walsh) rather than a sum-of-squares, so the image $\bm{x}_k$ keeps its phase and the operator $\mathbf{A}_k$ stays linear.

We use Cartesian sampling, so each $\Omega_k$ is a set of phase-encoding lines.
A line has one phase-encoding coordinate in 2D and two in 3D.
Let $N$ be the number of lines in a fully sampled image and $n_k\in\{0,\ldots,N\}$ the number acquired for image $k$.
The acceleration factor of an acquired image is $R_k=N/n_k\geq 1$.
We measure the total budget $\beta\in(0,M]$ in units of fully sampled images:
\begin{equation}
 \beta=\sum_{k=0}^{M-1}\frac{n_k}{N}.
 \label{eq:budget}
\end{equation}
The overall acceleration of the series is then $M/\beta$.
The central calibration lines used to estimate $\bm{s}_c$ count toward $n_k$.
For example, sampling three images at $(R_0,R_1,R_2)=(2,6,6)$ gives $\beta=5/6\approx0.83$, the same budget as sampling all three uniformly at $R=3.6$.
Our goal is to choose the $(R_0,R_1,R_2)$ under a fixed $\beta$ so that the final parameter map is as accurate as possible.

\subsection{Signal Model and the Image Anchor}
\label{sec:method-signal}

In saturation-recovery $T_1$ mapping, a saturation pulse removes the longitudinal magnetization, which then recovers with the longitudinal relaxation time $T_1>0$ of the tissue.
The map $\bm{T}_1\in\mathbb{R}_{>0}^{P}$ collects this value at every pixel or voxel.
Each target image $\bm{x}_k$ is acquired after a recovery delay $\tau_k>0$.
The anchor $\bm{x}_0$ is acquired without the saturation pulse, so it shows the fully recovered signal.
Under the ideal model~\cite{chow2014sasha},
\begin{equation}
 \bm{x}_0=\bm{a},\qquad \bm{x}_k=\bm{a}\odot\bm{\rho}_k,\qquad \bm{\rho}_k=\bm{1}-\bm{b}\odot \exp(-\tau_k/\bm{T}_1),\qquad k\geq1.
 \label{eq:ratio}
\end{equation}
Here $\bm{a}\in\mathbb{C}^{P}$ is the recovered signal including its phase, $\bm{b}\in(0,1]^{P}$ is the saturation efficiency, and $\bm{1}\in\mathbb{R}^{P}$ is the all-ones vector.
The real factor $\bm{\rho}_k\in[0,1]^{P}$ is the fraction of signal recovered at delay $\tau_k$.
The exponential and the division act elementwise, and $\bm{T}_1$ is the map we want to estimate.


The same idea applies to $T_2$ mapping with $T_2$ preparation, which uses the unprepared image ($\tau_0=0$) as anchor and $\bm{\rho}_k=\exp(-\tau_k/\bm{T}_2)$.
In this case $\tau_k\geq0$ is the preparation time and $\bm{T}_2\in\mathbb{R}_{>0}^{P}$ is the map of transverse relaxation times.

\subsection{Anchor-Guided Reconstruction Network}
\label{sec:method-network}

\method{} is a network $f_{\bm{\theta}}$ with weights $\bm{\theta}\in\mathbb{R}^{D}$, where $D\in\mathbb{N}$ is the number of weights.
It maps the measurements $\{\bm{y}_k\}$ to all $M$ reconstructed images together.
Information flows from the anchor to the targets.
It is an unrolled network with $L$ stages.
Stage $l\in\{0,\ldots,L-1\}$ refines the current estimates $\bm{x}_k^{(l)}\in\mathbb{C}^{P}$ into $\bm{x}_k^{(l+1)}$.
The first estimate is the zero-filled image $\bm{x}_k^{(0)}=\mathbf{A}_k^{H}\bm{y}_k$, which contains aliasing from the missing lines.
The final output is $\hat{\bm{x}}_k=\bm{x}_k^{(L)}$.
To use neighboring anatomy, each image is processed as a stack of three adjacent slices, the data-consistency step below is applied to every slice in the stack, and the output is read from the center slice.
Each stage has three parts: feature exchange, a residual update, and a data-consistency step.

\paragraph{Feature exchange.}
An anchor encoder maps the current anchor estimate to a pyramid of feature tensors $\mathbf{H}_0^{(j)}\in\mathbb{R}^{d_j\times p_j}$ at resolution levels $j=1,\ldots,J$.
Here $J\in\mathbb{N}$ is the number of levels, $d_j\in\mathbb{N}$ the number of channels, and $p_j\in\mathbb{N}$ the number of spatial positions at level $j$.
A target encoder, with weights shared across targets, maps each target estimate to its own pyramid $\mathbf{H}_k^{(j)}\in\mathbb{R}^{d_j\times p_j}$.
Each encoder also receives the image's timing $\tau_k$ and its sampling rate $n_k/N$ as constant input channels.
The target decoder then fuses the two pyramids.
At each skip level $j$ it concatenates the target's skip features $\mathbf{H}_k^{(j)}$, the anchor features $\mathbf{H}_0^{(j)}$, and the upsampled decoder features.
At the coarsest level it adds a $1\times1$ convolution of the concatenated target and anchor features to the target features, with the convolution initialized to zero. 
Local fusion uses matching locations because the images are registered.
The exchange is one-directional: the anchor branch uses only its own measurements and estimate, and the targets do not exchange features with each other.

\paragraph{Allocation conditioning.}
How much QuAnchor should trust each input depends on how densely it was sampled. We give QuAnchor the sampling-rate vector $\bm{q}=(n_0/N,\ldots,n_{M-1}/N)\in[0,1]^{M}$, which is zero for an image without measurements.
A small network maps $\bm{q}$ to a per-channel scale and shift (feature-wise linear modulation, FiLM~\cite{perez2018film})
 that modulate the output features of both encoders at every resolution in every stage.
The last layer of this network is initialized to zero, so conditioning starts as the identity.
This lets one model handle several budget allocations for a given sequence and number of images.

\paragraph{Residual update.}
For each target, the decoder outputs a complex residual $\bm{r}_k^{(l)}\in\mathbb{C}^{P}$, and the proposed image $\bm{z}_k^{(l)}\in\mathbb{C}^{P}$ is
\begin{equation}
 \bm{z}_k^{(l)}=\bm{x}_k^{(l)}+\bm{r}_k^{(l)}.
 \label{eq:proposal}
\end{equation}
The anchor has its own encoder and decoder that produce its proposal $\bm{z}_0^{(l)}=\bm{x}_0^{(l)}+\bm{r}_0^{(l)}$ from the anchor estimate alone.

\paragraph{Soft data consistency.}
QuAnchor works on a single complex coil-combined image, whereas the measurements are per coil.
Each proposal is therefore made consistent with the acquired lines separately for every coil.
We first expand the proposal to all $C$ coils with the sensitivity maps, giving the predicted k-space $\tilde{\bm{g}}_{k,c}^{(l)}=\mathbf{F}(\bm{s}_c\odot \bm{z}_k^{(l)})\in\mathbb{C}^{P}$.
On the acquired locations $\Omega_k$ of each coil we then move $\tilde{\bm{g}}_{k,c}^{(l)}$ toward the measurements to obtain $\hat{\bm{g}}_{k,c}^{(l)}\in\mathbb{C}^{P}$.
We combine the coils back into one image with the conjugate sensitivities:
\begin{equation}
\begin{aligned}
 \hat{\bm{g}}_{k,c}^{(l)}&=\tilde{\bm{g}}_{k,c}^{(l)}+\alpha_l\,\mathbf{P}_{\Omega_k}^{\top}\bigl(\bm{y}_{k,c}-\mathbf{P}_{\Omega_k}\tilde{\bm{g}}_{k,c}^{(l)}\bigr),\\
 \bm{x}_k^{(l+1)}&=\sum_{c=1}^{C}\bm{s}_c^{*}\odot\bigl(\mathbf{F}^{-1}\hat{\bm{g}}_{k,c}^{(l)}\bigr),
\end{aligned}
\label{eq:dc}
\end{equation}
where $\bm{s}_c^{*}$ is the complex conjugate of $\bm{s}_c$, $\mathbf{P}_{\Omega_k}^{\top}\in\{0,1\}^{P\times m_k}$ places the acquired values back on the full grid, and $\alpha_l=\sigma(\eta_l)\in(0,1)$ is the step size.
The scalar $\eta_l\in\mathbb{R}$ is learned and $\sigma$ is the logistic sigmoid.
Setting $\alpha_l=1$ would replace the proposal on the acquired lines with the measurements.
A smaller $\alpha_l$ blends the two, which tolerates noisy data, as in the soft k-space data-consistency layer of~\cite{schlemper2018deep}.

\subsection{Map Fitting and Training}
\label{sec:method-training}
A sequence-specific fitter $\mathcal{T}:\mathbb{C}^{P\times M}\to\mathbb{R}_{>0}^{P}$ converts the reconstructed series into a parameter map $\hat{\bm{T}}=\mathcal{T}(\hat{\bm{x}}_0,\ldots,\hat{\bm{x}}_{M-1})$.
For $T_1$, $\mathcal{T}$ matches the saturation-recovery contrasts to a dictionary.
For $T_2$, $\mathcal{T}$ is a weighted log-linear regression of the contrast magnitudes.
Let $\bm{x}_k^{\mathrm{ref}}\in\mathbb{C}^{P}$ be the fully sampled reference image, combined with the same sensitivity maps.
For vectors $\bm{u},\bm{v}\in\mathbb{C}^{P}$ with $\bm{v}\neq\bm{0}$, write $\mathrm{rel}(\bm{u},\bm{v})=\operatorname{mean}|\bm{u}-\bm{v}|\,/\operatorname{mean}|\bm{v}|\in\mathbb{R}_{\geq0}$, where $|\cdot|$ is the elementwise magnitude.
QuAnchor is trained with
\begin{equation}
 \mathcal{L}=\lambda_{\mathrm{img}}\mathcal{L}_{\mathrm{img}}
 +\lambda_{\mathrm{ssim}}\mathcal{L}_{\mathrm{ssim}}
 +\lambda_{\mathrm{k}}\mathcal{L}_{\mathrm{k}}
 +\lambda_{\mathrm{map}}\mathcal{L}_{\mathrm{map}},
 \label{eq:loss}
\end{equation}
where $\lambda_{\mathrm{img}},\lambda_{\mathrm{ssim}},\lambda_{\mathrm{k}},\lambda_{\mathrm{map}}\geq0$ are scalar weights.
The three image terms are
\begin{align}
 \mathcal{L}_{\mathrm{img}}&=\sum_{k=0}^{M-1} w_k\,\mathrm{rel}(\hat{\bm{x}}_k,\bm{x}_k^{\mathrm{ref}}),\\
 \mathcal{L}_{\mathrm{ssim}}&=\sum_{k=0}^{M-1} w_k\bigl(1-\mathrm{SSIM}(|\hat{\bm{x}}_k|,|\bm{x}_k^{\mathrm{ref}}|)\bigr),\\
 \mathcal{L}_{\mathrm{k}}&=\sum_{k=0}^{M-1} w_k\,\mathrm{rel}(\mathbf{F}\hat{\bm{x}}_k,\mathbf{F}\bm{x}_k^{\mathrm{ref}}),
 \label{eq:loss-img}
\end{align}
Here $\mathbf{F}$ acts on the coil-combined image.
The weights $w_k\in[0,1]$ sum to one over the images that have acquired lines, and the anchor receives half the weight of a target.

We use an L1 error because it preserves edges better than an L2 error~\cite{zhao2017loss}.
The k-space term penalizes each frequency separately, including the small high-frequency components whose loss causes blur~\cite{jiang2021focal}.

\subsection{How a Dense anchor Helps}
\label{sec:method-analysis}

A denser anchor can lower map error in two ways.
First, the anchor is itself one of the fitted signals, so a more accurate anchor improves the fit even if the targets are unchanged.
Second, QuAnchor can use the anchor to improve the targets; we call this \emph{reconstruction transfer}.
To separate the two, we cross two allocations, uniform and dense-anchor, with two conditions, anchor information on or off.
In the off condition, the target branches cannot access the anchor, but the reconstructed anchor is still used in the fit.
Let $E_{d,i}\geq0$ be the map error in ms for allocation $d\in\{\mathrm{uniform},\mathrm{dense}\}$ and condition $i\in\{\mathrm{on},\mathrm{off}\}$.
The interaction $I\in\mathbb{R}$ is
\begin{equation}
 I=\bigl(E_{\mathrm{dense},\mathrm{off}}-E_{\mathrm{dense},\mathrm{on}}\bigr)
  -\bigl(E_{\mathrm{uniform},\mathrm{off}}-E_{\mathrm{uniform},\mathrm{on}}\bigr).
 \label{eq:interaction}
\end{equation}
Each bracket is the gain from anchor access under one allocation.
A positive $I$ means anchor access helps more when the anchor is densely sampled.
All four conditions use the same total budget and the same coil calibration, so $I$ isolates transfer from the direct fitting benefit.
\section{Experiments and Results}
\label{sec:experiments}

\subsection{Experimental Design}
\label{sec:design}

\subsubsection{Datasets and Subject Splits}
The preclinical cohort comprises nine subjects scanned on a Siemens scanner using a free-breathing 3D saturation-recovery sequence for left atrial $T_1$ mapping at $1\times1\times1$\,mm$^3$ isotropic resolution.
Each examination contains three volumes: an anchor without a saturation pulse and two saturation-recovery targets. Five subjects had a 110/150\,ms timing pair and four had a 200/400\,ms pair.
The acquisition used ECG gating and respiratory navigator gating for motion compensation. The original acquisition time averaged 40 minutes for the three volumes per subject.
The scanner protocol specifies a parallel-imaging acceleration factor of 1. Undersampling is performed retrospectively by selecting phase-encoding lines after acquisition.

The public benchmark uses 2D short-axis cardiac $T_2$ mapping from CMRxRecon~\cite{wang2024cmrxrecon}.
Each slice has an anchor at 0\,ms and two target images with $T_2$ preparation times of 35 and 55\,ms.
Retrospective undersampling provides a reproducible proof of concept for the allocation strategy under transverse relaxation.

Public clinical subjects are assigned to training, validation, and test sets in proportions of 75\%, 9\%, and 16\% (subject split: 90, 10, 20).
All slices and both mapping series from a subject remain in the same split, preventing information leakage through related acquisitions.
The preclinical evaluation uses nine-fold leave-one-subject-out cross-validation. 
Each fold uses 7 subjects for training, 1 for validation and 1 for testing, so every subject is tested once.
No network sees its test subjects at any stage.

\subsubsection{Baselines}
We compare methods that represent independent reconstruction and cross-contrast sharing.
Compressed sensing total-variation regularization~\cite{lustig2007sparse} and E2E-VarNet~\cite{sriram2020varnet} provide per-image baselines.
PromptMR uses neighboring contrasts~\cite{xin2024promptmr}, while jCAN provides explicit image guidance~\cite{sun2024jcan}.
Keyhole substitution~\cite{vanvaals1993keyhole} tests whether simpler reuse of the anchor explains the benefit.
We also include a JoJoNet-inspired model on our backbone~\cite{zhao2022jojonet}. It uses the same fixed allocations as the other methods and does not learn its sampling.
All learned methods use the same subject splits and validation tuning.
All methods receive identical masks at a given allocation.
We also run QuAnchor with uniform allocation, which separates acquisition design from architectural differences.

\subsubsection{Implementation}
We implement QuAnchor with a CNN backbone that has $L=12$ stages, and each stage has encoders and decoders with four resolution levels and 32, 64, 128, and 256 channels.
Each level uses two $3\times3$ convolutions with instance normalization and LeakyReLU.
For $T_2$, each of the $L=12$ stages has its own weights (50.7M parameters). For $T_1$, all stages share one set of weights (5M parameters), because the preclinical training set is small~\cite{aggarwal2019modl}.
The input and output stacks of three adjacent slices (2.5D approach), leveraging the slice dimension in both 2D and 3D data.We train QuAnchor with anchor acceleration drawn from 1 to 2 and target acceleration from 4 to 6. 
We train the uniform allocation model from scratch at the fixed allocation $R=(3.6,3.6,3.6)$.
It uses the same schedule, loss weights, and validation tuning as QuAnchor.
Each model also has its own guidance-off version, trained with withheld anchor access, so the two models are treated the same.

We use AdamW with batch size 8, bfloat16 mixed precision, gradient clipping at norm 1, linear warm-up, and cosine learning-rate decay.
QuAnchor trains for 300 epochs with learning rate $2\times10^{-4}$, weight decay $10^{-4}$, and 3\% warm-up.
Validation runs every 10 epochs on four fixed allocations, and we keep the checkpoint with the lowest composite validation loss.
The loss weights $(\lambda_{\mathrm{img}}, \lambda_{\mathrm{ssim}}, \lambda_{\mathrm{k}}, \lambda_{\mathrm{map}})$ were $(1.27, 1.40, 0.55, 0.13)$ for $T_2$ mapping and $(1.19, 1.58, 0.45, 0.19)$ for $T_1$ mapping. All these loss weights are obtained with hyperparameter grid search.
To obtain the ROI for quantitative mapping, the public T2 dataset provides myocardial segmentation. We segment our in-house data with ITK-SNAP semi-automatic segmentation. 
All models train on one NVIDIA H200 GPU.  For T2 mapping, QuAnchor trains  in average 3.8 hours with a peak memory of 39\,GB. For T1 mapping, QuAnchor trains in average 2.9 hours with a peak memory of 26 GB. Every confidence intervals reported here uses 20,000 subject-bootstrap resample. 
All map errors are pixelwise ROI MAE. Table 1 also reports the regional average error defined in Section 4.2.


\subsubsection{Controlled Comparisons and Ablations}
The transfer experiment crosses two allocations with two conditions for anchor access at a fixed total budget.
The enabled condition receives anchor features, while the withheld condition disables all routes from anchor content to target updates.
Both conditions retain the reconstructed anchor for fitting and use matched coil estimates.
A separate sweep fixes target acceleration at $6$ while varying anchor acceleration over $1$, $1.6$, $2$, $3$, and $4.8$.
To experiment anchor guidance, we also restrict the anchor to its central calibration region only.
To ablate components, we remove feature fusion, allocation conditioning, residual updates, and map supervision.

\begin{figure*}[]
  \centering
  \includegraphics[width=0.75\textwidth]{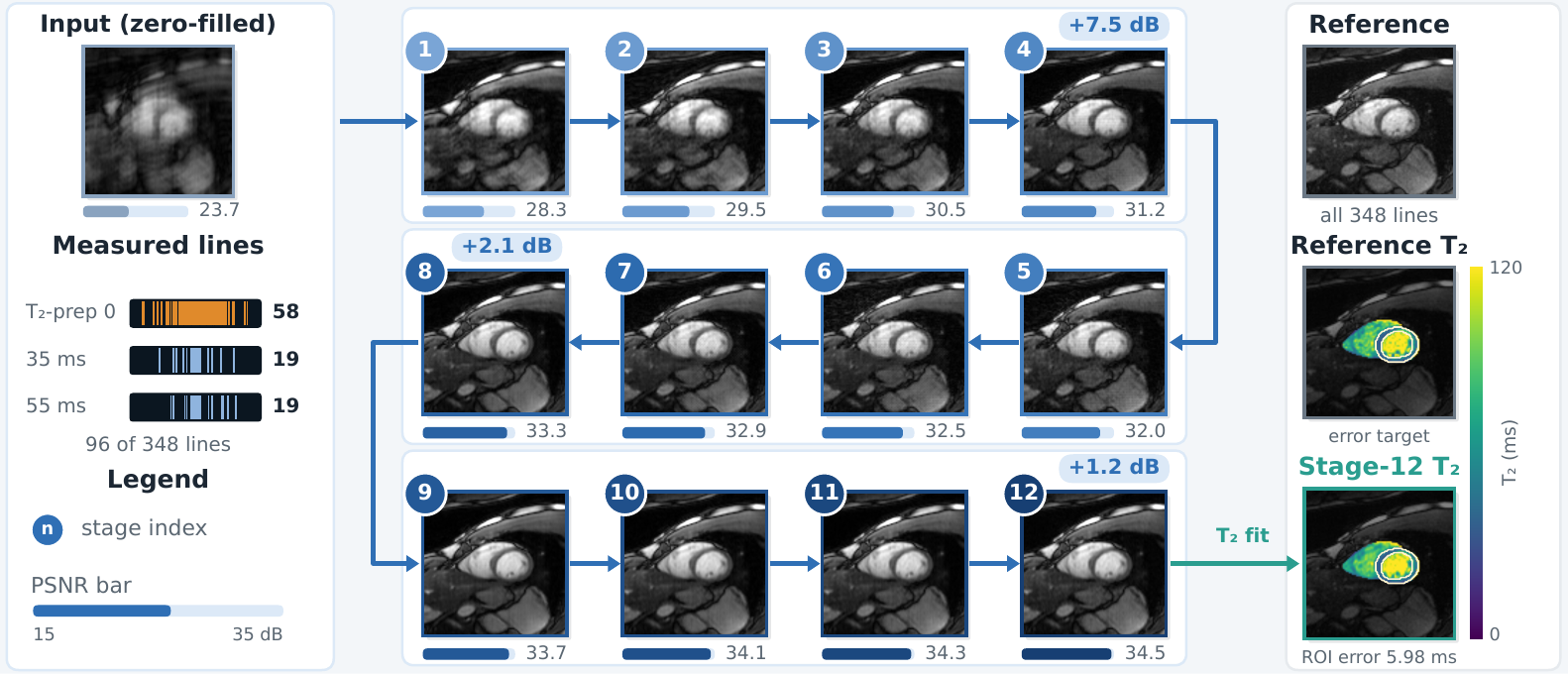}
  \caption{Stage-wise reconstruction by QuAnchor of a $T_2$ test slice using the 12-stage network at the 96-line $R=(2,6,6)$ allocation. Image quality improves across stages before fitting the final $T_2$ map. The ROI error is the pixelwise ROI MAE.}
  \label{fig:stages}
\end{figure*}

\subsection{Experimental Results}
\label{sec:results}

\subsubsection{Default Sampling Budget}
\begin{figure*}[]
  \centering
  \includegraphics[width=\textwidth]{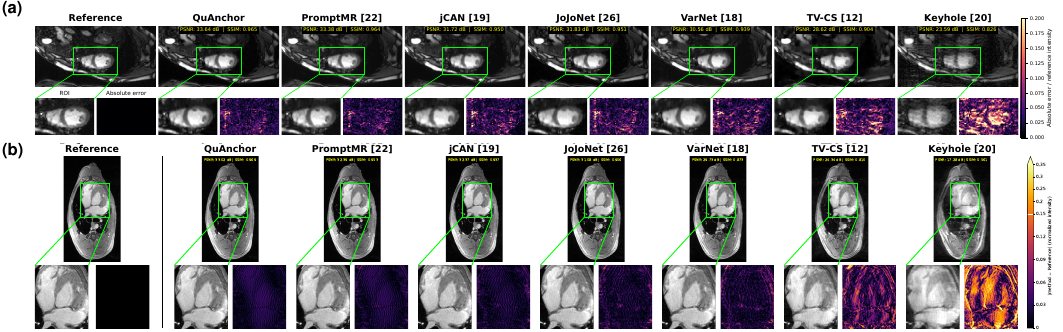}
  \caption{Comparison of QuAnchor with baselines under the (2,6,6) sampling-budget experiments. (a) 2D CMRxRecon $T_2$ reconstruction and absolute-error comparison. (b) Preclinical 3D saturation-recovery $T_1$ reconstruction and absolute-error comparison.}
  \label{fig:recon}
\end{figure*}

We use $R=(2,6,6)$ as the default allocation. It has the same budget as
uniform sampling at $R=(3.6,3.6,3.6)$.
Figure~\ref{fig:budget} compares QuAnchor with the baselines at four sampling settings.
For both maps QuAnchor has the lowest error at (2,8,8) and (2,6,6).
PromptMR comes close.
For $T_2$ PromptMR is slightly lower at (2,2,2) (4.05 against 4.08\,ms), and JoJoNet is within 0.1\,ms of QuAnchor at both (2,4,4) and (2,2,2).
For $T_1$ PromptMR is slightly lower at (2,4,4) (14.40 against 14.58\,ms).
JoJoNet is clearly worse for $T_1$.
Figure~\ref{fig:stages} follows one $T_2$ test slice through all the 12 stages.
The PSNR rises from 23.7\,dB at the zero-filled input to 34.5\,dB at the
last stage, while most of the gain comes early. 
Figure~\ref{fig:recon} compares the methods on one example from each dataset. 
QuAnchor has the highest PSNR in both examples (33.64\,dB for $T_2$ and 33.02\,dB for $T_1$). PromptMR is next (33.38\,dB for $T_2$ and 32.39\,dB for $T_1$).
Keyhole substitution has the largest errors.

\subsubsection{Information Transfer from the anchor}
We report two errors here, both in ms.
The pixelwise error is the mean absolute difference between the estimated and reference maps over the ROI.
The regional average error is the absolute difference between the ROI average of the estimate and that of the reference.
In the regional error, errors of opposite sign cancel out, so it shows the bias of the region. 
The pixelwise error does not cancel them, so it also captures noise and local errors. s.

With guidance the dense split has a lower pixelwise error for $T_1$ (16.55 against 17.42\,ms) and no clear difference for $T_2$, and a lower regional error for both maps.
Without guidance its pixelwise error is higher for both maps, while its regional error is lower for $T_2$ and no clear difference for $T_1$.
So the two errors disagree only when guidance is off, where the dense split has less bias but more noise.
In both errors guidance helps the dense split more than the uniform split (pixelwise $T_1$: 2.61 against 0.98\,ms), although the regional interaction is small for $T_2$ and its interval reaches zero for $T_1$.
Several intervals end close to zero, so we read these results as a trend, not a firm effect.

\begin{table}[t]
\centering
\caption{Mean error over test subjects with and without guidance for the dense-anchor allocation, $R=(2,6,6)$, and uniform allocation, $R=(3.6,3.6,3.6)$ The Difference is uniform minus anchor-dense, so a positive value favors the dense split. The interaction $I$ is the difference with guidance on minus the difference with guidance off. Brackets give 95\% paired subject-bootstrap intervals.}
\label{tab:guidance}
\begin{tabular}{lcccc}
\toprule
 & \multicolumn{2}{c}{Pixelwise} & \multicolumn{2}{c}{Regional} \\
\cmidrule(lr){2-3}\cmidrule(lr){4-5}
 & $T_1 (ms)$ & $T_2 (ms)$ & $T_1 (ms)$ & $T_2 (ms)$ \\
\midrule
\multicolumn{5}{l}{\emph{Guidance on}} \\
Uniform      & 17.42 & 6.68 & 6.00 & 2.17 \\
Dense anchor & 16.55 & 6.46 & 4.80 & 1.20 \\
Difference   & 0.87 [0.02, 1.75] & 0.22 [$-$0.19, 0.66] & 1.20 [0.25, 2.13] & 0.97 [0.54, 1.47] \\
\midrule
\multicolumn{5}{l}{\emph{Guidance off}} \\
Uniform      & 18.40 & 6.94 & 8.00 & 2.12 \\
Dense anchor & 19.16 & 7.40 & 7.80 & 1.32 \\
Difference   & $-0.76$ [$-1.73$, $-0.01$] & $-0.46$ [$-0.78$, $-0.13$] & 0.20 [$-0.83$, 1.42] & 0.81 [0.36, 1.31] \\
\midrule
Interaction $I$ & 1.64 [0.04, 3.27] & 0.68 [0.38, 1.02] & 1.00 [0.00, 2.45] & 0.17 [0.03, 0.33] \\
\bottomrule
\end{tabular}
\end{table}


\begin{table}[]
\centering
\setlength{\tabcolsep}{4pt}
\caption{Effect of anchor sampling density on QuAnchor with targets sampling fixed
at R=6 for the public T2 data. $T_2$ error is myocardial pixelwise MAE.}
\label{tab:prior-density}
\begin{tabular}{ccc}
\hline
\textbf{Anchor acc.} & \textbf{PSNR (dB}) $\uparrow$ & \textbf{$T_2$ error (ms)} $\downarrow$\\
\hline
1.00 & 35.01 & 5.92 \\
1.61 & 34.75 & 6.24 \\
2.00 & 34.44 & 6.46 \\
2.97 & 33.12 & 6.91 \\
4.83 & 31.94 & 9.60 \\
\hline
\end{tabular}
\end{table}

With target sampling fixed, denser anchor sampling improved target
PSNR from 31.94 to 35.01\,dB. And, pixelwise ROI MAE $T_2$ error monotonically increases
for sparser anchors.

We also limit guidance to the central calibration region of the anchor so that only its low frequencies contribute. We use anchor's central 12\% of the phase-encoding lines (in ky direction) for $T_1$ and anchor’s 24 central phase-encoding lines for $T_2$.
The $T_1$ error then rises from 16.55 to 17.92~ms and the target PSNR falls from 33.46 to 32.71~dB.
The $T_2$ error rises from 6.46 to 7.11~ms and the PSNR falls from 34.44 to 33.36~dB.
Both errors remain below those without guidance (19.16 and 7.40~ms).
The low frequencies therefore provide part of the benefit and the higher frequencies add to it.

\subsubsection{Contribution of the Reconstruction Components}
Table 3 removes each component in turn: feature fusion, allocation conditioning, map supervision, and residual updates. It also replaces feature fusion with global cross-attention.


\begin{table}[]
\centering
\setlength{\tabcolsep}{4pt}
\caption{Reconstruction component comparisons (mean PSNR of the targets) on the test set using the
QuAnchor model and a (2, 6, 6) allocation. $T_1/T_2$ error is ROI
pixelwise MAE. 
}
\label{tab:reconstruction_ablation}
\begin{tabular}{@{}lcc||cc@{}}
\hline
& \multicolumn{2}{c||}{\textbf{$T_1$ reconstruction}}
& \multicolumn{2}{c}{\textbf{$T_2$ reconstruction}} \\
\cline{2-5}
\textbf{Model}
& \textbf{PSNR (dB)} $\uparrow$
& \textbf{map error (ms)} $\downarrow$
& \textbf{PSNR (dB)} $\uparrow$
& \textbf{map error (ms)} $\downarrow$ \\
\hline
Full QuAnchor
    & 33.46 & 16.55 & 34.44 & 6.46 \\
w/o feature fusion
    & 32.01 & 18.76 & 32.92 & 7.40 \\
w/o allocation cond.
    & 33.11 & 17.33 & 34.15 & 6.88 \\
w/o map supervision
    & 33.04 & 17.51 & 34.14 & 6.97 \\
w/o residual updates
    & 32.79 & 17.83 & 33.77 & 6.96 \\
\begin{tabular}[c]{@{}l@{}}
global cross-attention 
\end{tabular}
    & 32.36 & 18.55 & 33.14 & 7.24 \\
\hline
\end{tabular}
\end{table}

\section{Discussion}
\label{sec:discussion}



Our clearest finding is that the value of extra anchor samples depends on how QuAnchor uses them.
For $T_2$ guidance lowers the pixelwise error more under the anchor-dense split than under the uniform split (interaction 0.68~ms, 95\% CI: 0.38 to 1.02~ms).
The $T_1$ results (interaction 1.64~ms, 95\% CI: 0.04 to 3.27~ms) and the regional errors point the same way, but more weakly.
Our results do not fully establish that the anchor-dense split is better than uniform sampling.
With guidance its pixelwise error is only slightly lower, which is inconclusive for $T_2$ and borderline for $T_1$, where only five of nine subjects favor it.
Without guidance it is higher for both maps, likely because the other two images lose more from having fewer lines than the map fit gains from a better anchor.

For the interaction $I$ experiment, we test one anchor-dense split against uniform sampling at one total budget. So we cannot say which split is best or whether the findings hold at other budgets.
The data $T_1$ is preclinical and come from only nine subjects, so bootstrap intervals may underestimate the uncertainty.
The $T_1$ region also includes blood together with muscle, which have different $T_1$ values, so the regional error is not specific to one tissue.
QuAnchor fuses the anchor and the targets at matching locations, and it assumes the images are aligned.
Possible motion between contrasts would weaken this match.
Future work will restrict the $T_1$ region to muscle and register the images explicitly before fusion.
We undersample fully sampled data retrospectively and do not test a prospective scan.
Larger clinical studies with prospectively accelerated scans should test these findings.


\section*{Disclosure of AI use}
Use of AI tools: The authors wrote the paper and take full responsibility for its content. AI tools were used for proofreading and grammar checks and to help prepare internal feedback on drafts.
\bibliographystyle{ipmi_splncs04}
\bibliography{ref}

@article{chow2014sasha,
  author = {Chow, Kelvin and Flewitt, Jacqueline A. and Green, Jordin D. and Pagano, Joseph J. and Friedrich, Matthias G. and Thompson, Richard B.},
  title = {Saturation recovery single-shot acquisition ({SASHA}) for myocardial {T1} mapping},
  journal = {Magnetic Resonance in Medicine},
  year = {2014},
  volume = {71},
  number = {6},
  pages = {2082--2095},
  doi = {10.1002/mrm.24878},
  url = {https://doi.org/10.1002/mrm.24878}
}

@article{bilgic2011multicontrast,
  author = {Bilgic, Berkin and Goyal, Vivek K. and Adalsteinsson, Elfar},
  title = {Multi-contrast reconstruction with {Bayesian} compressed sensing},
  journal = {Magnetic Resonance in Medicine},
  year = {2011},
  volume = {66},
  number = {6},
  pages = {1601--1615},
  doi = {10.1002/mrm.22956},
  url = {https://doi.org/10.1002/mrm.22956}
}

@inproceedings{zhou2020dudornet,
  author = {Zhou, Bo and Zhou, S. Kevin},
  title = {{DuDoRNet}: Learning a Dual-Domain Recurrent Network for Fast {MRI} Reconstruction With Deep {T1} Prior},
  booktitle = {Proceedings of the IEEE/CVF Conference on Computer Vision and Pattern Recognition},
  year = {2020},
  pages = {4273--4282},
  url = {https://openaccess.thecvf.com/content_CVPR_2020/html/Zhou_DuDoRNet_Learning_a_Dual-Domain_Recurrent_Network_for_Fast_MRI_Reconstruction_CVPR_2020_paper.html}
}

@article{sun2024jcan,
  author = {Sun, Kaicong and Wang, Qian and Shen, Dinggang},
  title = {Joint Cross-Attention Network With Deep Modality Prior for Fast {MRI} Reconstruction},
  journal = {IEEE Transactions on Medical Imaging},
  year = {2024},
  volume = {43},
  number = {1},
  pages = {558--569},
  doi = {10.1109/TMI.2023.3314008},
  url = {https://doi.org/10.1109/TMI.2023.3314008}
}

@article{dar2020prior,
  author = {Dar, Salman U. H. and Yurt, Mahmut and Shahdloo, Mohammad and Ildiz, Muhammed Emrullah and T{\i}naz, Berk and {\c{C}}ukur, Tolga},
  title = {Prior-Guided Image Reconstruction for Accelerated Multi-Contrast {MRI} via Generative Adversarial Networks},
  journal = {IEEE Journal of Selected Topics in Signal Processing},
  year = {2020},
  volume = {14},
  number = {6},
  pages = {1072--1087},
  doi = {10.1109/JSTSP.2020.3001737},
  url = {https://doi.org/10.1109/JSTSP.2020.3001737}
}

@article{polak2020jvn,
  author = {Polak, Daniel and Cauley, Stephen and Bilgic, Berkin and Gong, Enhao and Bachert, Peter and Adalsteinsson, Elfar and Setsompop, Kawin},
  title = {Joint multi-contrast variational network reconstruction ({jVN}) with application to rapid {2D} and {3D} imaging},
  journal = {Magnetic Resonance in Medicine},
  year = {2020},
  volume = {84},
  number = {3},
  pages = {1456--1469},
  doi = {10.1002/mrm.28219},
  url = {https://doi.org/10.1002/mrm.28219}
}

@inproceedings{xin2024promptmr,
  author = {Xin, Bingyu and Ye, Meng and Axel, Leon and Metaxas, Dimitris N.},
  title = {Fill the {K-Space} and Refine the Image: Prompting for Dynamic and Multi-Contrast {MRI} Reconstruction},
  booktitle = {Statistical Atlases and Computational Models of the Heart. Regular and CMRxRecon Challenge Papers},
  series = {Lecture Notes in Computer Science},
  volume = {14507},
  publisher = {Springer},
  year = {2024},
  pages = {261--273},
  doi = {10.1007/978-3-031-52448-6_25},
  url = {https://link.springer.com/chapter/10.1007/978-3-031-52448-6}
}

@misc{zhao2022jojonet,
  author = {Zhao, Lin and Chen, Xiao and Chen, Eric Z. and Liu, Yikang and Shen, Dinggang and Chen, Terrence and Sun, Shanhui},
  title = {{JoJoNet}: Joint-contrast and Joint-sampling-and-reconstruction Network for Multi-contrast {MRI}},
  year = {2022},
  eprint = {2210.12548},
  archivePrefix = {arXiv},
  primaryClass = {eess.IV},
  note = {arXiv preprint},
  doi = {10.48550/arXiv.2210.12548},
  url = {https://arxiv.org/abs/2210.12548}
}

@article{zhang2024mclaro,
  author = {Zhang, Jinwei and Nguyen, Thanh D. and Solomon, Eddy and Li, Chao and Zhang, Qihao and Li, Jiahao and Zhang, Hang and Spincemaille, Pascal and Wang, Yi},
  title = {{mcLARO}: Multi-contrast learned acquisition and reconstruction optimization for simultaneous quantitative multi-parametric mapping},
  journal = {Magnetic Resonance in Medicine},
  year = {2024},
  volume = {91},
  number = {1},
  pages = {344--356},
  doi = {10.1002/mrm.29854},
  url = {https://doi.org/10.1002/mrm.29854}
}

@article{liu2025srmnet,
  author = {Liu, Yuxuan and Sun, Kaicong and Qi, Haikun and Yang, Junwei and Zong, Xiaopeng and Pan, Yongsheng and Gu, Yuning and He, Sifan and Zhang, Han and Zhang, Yu and Shen, Dinggang},
  title = {{SRM-Net}: Joint Sampling and Reconstruction and Mapping Network for Accelerated {3T} Brain Multi-Parametric {MR} Imaging},
  journal = {IEEE Transactions on Biomedical Engineering},
  year = {2025},
  volume = {72},
  number = {6},
  pages = {1811--1824},
  doi = {10.1109/TBME.2024.3523480},
  url = {https://doi.org/10.1109/TBME.2024.3523480}
}

@article{kellman2014optimized,
  author = {Kellman, Peter and Xue, Hui and Chow, Kelvin and Spottiswoode, Bruce S. and Arai, Andrew E. and Thompson, Richard B.},
  title = {Optimized saturation recovery protocols for {T1}-mapping in the heart: Influence of sampling strategies on precision},
  journal = {Journal of Cardiovascular Magnetic Resonance},
  year = {2014},
  volume = {16},
  pages = {55},
  doi = {10.1186/s12968-014-0055-3},
  url = {https://doi.org/10.1186/s12968-014-0055-3}
}

@article{byanju2022teusqa,
  author = {Byanju, Riwaj and Klein, Stefan and Cristobal-Huerta, Alexandra and Hernandez-Tamames, Juan A. and Poot, Dirk H. J.},
  title = {Time efficiency analysis for undersampled quantitative {MRI} acquisitions},
  journal = {Medical Image Analysis},
  year = {2022},
  volume = {78},
  pages = {102390},
  doi = {10.1016/j.media.2022.102390},
  url = {https://doi.org/10.1016/j.media.2022.102390}
}

@article{zhang2017vsense,
  author = {Zhang, Yi and Heo, Hye-Young and Lee, Dong-Hoon and Jiang, Shanshan and Zhao, Xuna and Bottomley, Paul A. and Zhou, Jinyuan},
  title = {Chemical exchange saturation transfer ({CEST}) imaging with fast variably-accelerated sensitivity encoding ({vSENSE})},
  journal = {Magnetic Resonance in Medicine},
  year = {2017},
  volume = {77},
  number = {6},
  pages = {2225--2238},
  doi = {10.1002/mrm.26307},
  url = {https://doi.org/10.1002/mrm.26307}
}

@inproceedings{shor2026t1pilot,
  author = {Shor, Tamir and Freiman, Moti and Baskin, Chaim and Bronstein, Alex},
  title = {{T1-PILOT}: Physics-Informed Learned Optimized Trajectories for {T1} Mapping Acceleration},
  booktitle = {Proceedings of The 9th International Conference on Medical Imaging with Deep Learning},
  series = {Proceedings of Machine Learning Research},
  volume = {315},
  year = {2026},
  pages = {1969--1982},
  publisher = {PMLR},
  url = {https://proceedings.mlr.press/v315/shor26a.html}
}

@article{wang2024cmrxrecon,
  author = {Wang, Chengyan and Lyu, Jun and Wang, Shuo and others},
  title = {{CMRxRecon}: A publicly available k-space dataset and benchmark to advance deep learning for cardiac {MRI}},
  journal = {Scientific Data},
  year = {2024},
  volume = {11},
  pages = {687},
  doi = {10.1038/s41597-024-03525-4},
  url = {https://doi.org/10.1038/s41597-024-03525-4}
}

@inproceedings{sriram2020varnet,
  author = {Sriram, Anuroop and Zbontar, Jure and Murrell, Tullie and Defazio, Aaron and Zitnick, C. Lawrence and Yakubova, Nafissa and Knoll, Florian and Johnson, Patricia},
  title = {End-to-End Variational Networks for Accelerated {MRI} Reconstruction},
  booktitle = {Medical Image Computing and Computer Assisted Intervention},
  series = {Lecture Notes in Computer Science},
  volume = {12262},
  publisher = {Springer},
  year = {2020},
  pages = {64--73},
  doi = {10.1007/978-3-030-59713-9_7},
  url = {https://link.springer.com/chapter/10.1007/978-3-030-59713-9}
}

@article{guo2018freebreathing3d,
  author  = {Guo, Rui and Chen, Zhensen and Wang, Yishi and Herzka, Daniel A. and Luo, Jianwen and Ding, Haiyan},
  title   = {Three-dimensional free breathing whole heart cardiovascular magnetic resonance T1 mapping at 3 {T}},
  journal = {Journal of Cardiovascular Magnetic Resonance},
  year    = {2018},
  volume  = {20},
  pages   = {64},
  doi     = {10.1186/s12968-018-0487-2}
}

@article{si2024msava,
  author  = {Si, Dongyue and Guo, Rui and Cheng, Lan and Kong, Xiangchuang and Herzka, Daniel A. and Ding, Haiyan},
  title   = {Free-breathing three-dimensional simultaneous myocardial {T1} and {T2} mapping based on multi-parametric {SAturation}-recovery and {Variable}-flip-{Angle}},
  journal = {Journal of Cardiovascular Magnetic Resonance},
  year    = {2024},
  volume  = {26},
  pages   = {101065},
  doi     = {10.1016/j.jocmr.2024.101065}
}

@article{giri2009t2quantification,
  author  = {Giri, Shivraman and Chung, Yiu-Cho and Merchant, Ali and Mihai, Georgeta and Rajagopalan, Sanjay and Raman, Subha V. and Simonetti, Orlando P.},
  title   = {T2 quantification for improved detection of myocardial edema},
  journal = {Journal of Cardiovascular Magnetic Resonance},
  year    = {2009},
  volume  = {11},
  number  = {1},
  pages   = {56},
  doi     = {10.1186/1532-429X-11-56}
}

@article{vanvaals1993keyhole,
  author = {van Vaals, Joop J. and Brummer, Marijn E. and Dixon, W. Thomas and Tuithof, Hans H. and Engels, H. and Nelson, R. C. and Gerety, B. M. and Chezmar, J. L. and den Boer, J. A.},
  title = {{``Keyhole''} method for accelerating imaging of contrast agent uptake},
  journal = {Journal of Magnetic Resonance Imaging},
  year = {1993},
  volume = {3},
  number = {4},
  pages = {671--675},
  doi = {10.1002/jmri.1880030419},
  url = {https://doi.org/10.1002/jmri.1880030419}
}

@article{lustig2007sparse,
  author = {Lustig, Michael and Donoho, David and Pauly, John M.},
  title = {Sparse {MRI}: The application of compressed sensing for rapid {MR} imaging},
  journal = {Magnetic Resonance in Medicine},
  year = {2007},
  volume = {58},
  number = {6},
  pages = {1182--1195},
  doi = {10.1002/mrm.21391},
  url = {https://doi.org/10.1002/mrm.21391}
}

@article{beinart2013atrial,
  author = {Beinart, Roy and others},
  title = {Cardiac magnetic resonance {T1} mapping of left atrial myocardium},
  journal = {Heart Rhythm},
  year = {2013},
  volume = {10},
  number = {9},
  pages = {1325--1331},
  doi = {10.1016/j.hrthm.2013.05.003},
  url = {https://doi.org/10.1016/j.hrthm.2013.05.003}
}

@inproceedings{perez2018film,
  title={{FiLM}: Visual Reasoning with a General Conditioning Layer},
  author={Perez, Ethan and Strub, Florian and de Vries, Harm and Dumoulin, Vincent and Courville, Aaron},
  booktitle={Proceedings of the AAAI Conference on Artificial Intelligence},
  volume={32},
  number={1},
  year={2018}
}

@article{zhao2017loss,
  title={Loss functions for image restoration with neural networks},
  author={Zhao, Hang and Gallo, Orazio and Frosio, Iuri and Kautz, Jan},
  journal={IEEE Transactions on Computational Imaging},
  volume={3},
  number={1},
  pages={47--57},
  year={2017},
  publisher={IEEE}
}

@inproceedings{jiang2021focal,
  title={Focal frequency loss for image reconstruction and synthesis},
  author={Jiang, Liming and Dai, Bo and Wu, Wayne and Loy, Chen Change},
  booktitle={Proceedings of the IEEE/CVF International Conference on Computer Vision (ICCV)},
  pages={13919--13929},
  year={2021}
}

@article{schlemper2018deep,
  author  = {Schlemper, J. and Caballero, J. and Hajnal, J. V. and Price, A. N. and Rueckert, D.},
  title   = {A Deep Cascade of Convolutional Neural Networks for Dynamic {MR} Image Reconstruction},
  journal = {IEEE Transactions on Medical Imaging},
  volume  = {37},
  number  = {2},
  pages   = {491--503},
  month   = feb,
  year    = {2018}
}

@article{aggarwal2019modl,
  author  = {Aggarwal, Hemant K. and Mani, Merry P. and Jacob, Mathews},
  title   = {{MoDL}: Model-Based Deep Learning Architecture for Inverse Problems},
  journal = {IEEE Transactions on Medical Imaging},
  volume  = {38},
  number  = {2},
  pages   = {394--405},
  year    = {2019},
  doi     = {10.1109/TMI.2018.2865356}
}
%




\end{document}